\documentclass{article}

\usepackage{microtype}
\usepackage{graphicx}
\usepackage{subcaption}
\usepackage{booktabs} %
\usepackage{tikz}
\usetikzlibrary{arrows.meta,patterns,positioning}

\usepackage{hyperref}

\usepackage[preprint]{icml2026}

\usepackage{amsmath}
\usepackage{amssymb}
\usepackage{mathtools}
\usepackage{amsthm}

\usepackage[capitalize,noabbrev]{cleveref}

\theoremstyle{plain}
\newtheorem{theorem}{Theorem}[section]

\theoremstyle{definition}
\newtheorem{definition}[theorem]{Definition}

\theoremstyle{remark}

\newcommand{\R}{\mathbb{R}}

\newcommand{\E}{\mathbb{E}}
\newcommand{\Var}{\operatorname{Var}}

\newcommand{\Ap}{A^{+}_{j}}
\newcommand{\Am}{A^{-}_{j}}
\newcommand{\pip}{\pi^{+}_{j}}
\newcommand{\pim}{\pi^{-}_{j}}
\newcommand{\mpj}{m^{+}_{j}}
\newcommand{\mmj}{m^{-}_{j}}
\newcommand{\ct}{\tilde{c}}
\newcommand{\ut}{\tilde{u}}
\newcommand{\xt}{\tilde{x}}

\definecolor{orangy}{RGB}{213,94,0}

\icmltitlerunning{Beyond Content and Style: Partially Preserved Factors in Self-Supervised Learning from Augmentations}

\begin{document}

\twocolumn[
  \icmltitle{Beyond Content and Style: Partially Preserved Factors in Self-Supervised Learning from Augmentations}

  \icmlsetsymbol{equal}{*}

  \begin{icmlauthorlist}
    \icmlauthor{Ciarán M.~Gilligan-Lee}{equal,spotify,ucl}
    \icmlauthor{Beata Zjawin}{equal,ug}
    \icmlauthor{Ana Bel\'en Sainz}{ug}
  \end{icmlauthorlist}

  \icmlaffiliation{spotify}{Spotify, Dublin, Ireland}
  \icmlaffiliation{ucl}{Department of Physics and Astronomy, University College London, Gower Street, London, WC1E 6BT, UK}
  \icmlaffiliation{ug}{International Centre for Theory of Quantum Technologies, University of  Gda{\'n}sk, 80-309 Gda{\'n}sk, Poland}

  \icmlcorrespondingauthor{Ciarán M.~Gilligan-Lee}{ciaranl@spotify.com}
  \icmlcorrespondingauthor{Beata Zjawin}{beata.zjawin@ug.edu.pl}

  \icmlkeywords{Machine Learning, ICML, Representation Learning, Causal Representation Learning, Augmentations, Self-Supervised Learning}

  \vskip 0.3in
]

 \printAffiliationsAndNotice{\icmlEqualContribution}

\begin{abstract}
Identifiability results for self-supervised learning from augmentations recover the factors that every augmentation preserves and discard the rest, but only for encoders that align augmented views perfectly. Practical objectives such as InfoNCE deliberately stop short of perfect alignment to avoid collapse, and many well-used augmentation policies preserve many factors only some of the time: SimCLR's crops move an object on some draws and not on others, and its colour jitter changes the hues on most draws but not all. We study what happens to such partially preserved factors when the representations of augmented views are not perfectly aligned. For any representation, the expected distance between augmented views sharply bounds how differently a factor can be encoded in views that preserve and change it, so these factors are neither kept nor discarded but ``rationed'' by the distance between views and by how often they are preserved. If the factor is stored locally, in its own block, as would be desired in a \emph{causal} representation, exact alignment of augmented views is impossible, and we give a sharp lower bound on the misalignment between augmentations required to read such factors from their block. Experiments  on Causal3DIdent confirm both bounds: trained encoders retain partially preserved factors, and once a factor is stored locally it increases the distance between views. Learning causal factors from augmentations is therefore limited unless the causal structure is known in advance.
\end{abstract}

\section{Introduction}
\label{sec:intro}

Self-supervised learning from augmentations trains an encoder to map two augmented views of the same observation to nearby points \citep{chen2020simple, he2020momentum, grill2020bootstrap, zbontar2021barlow}. Such contrastive representations are now used well beyond images, for structured treatments \citep{corcoll2026contrastive} as well as structured search spaces \citep{tingey2021contrastive}. \Citet{vonkugelgen2021self} showed that such an encoder can provably identify the factors that every augmentation leaves unchanged, which they call \emph{content}. Any factor that an augmentation can change is \emph{style}, and the encoder learns to ignore it.

This guarantee holds only when the encoder maps augmented views to exactly the same point, and actual contrastive objectives deliberately don't target that. Perfect augmentation alignment is achieved by a constant encoder, which maps every input to the same point, so contrastive objectives pair augmentation alignment with a term that pushes different observations apart. For the InfoNCE loss \citep{oord2018representation} used by SimCLR \citep{chen2020simple}, with normalised representations $z,z^+$ of two views of one observation and $z_1,\dots,z_N$ of a batch,
\begin{equation*}
\mathcal{L}=\underbrace{-\tfrac{1}{\tau}\,\E\langle z,z^+\rangle}_{\text{alignment}}\;+\;\underbrace{\E\log\textstyle\sum_{k}e^{\langle z,z_k\rangle/\tau}}_{\text{uniformity}},
\end{equation*}
and the second term is lowered by spreading representations apart, at the expense of the first \citep{wang2020understanding}. Barlow Twins likewise balances an invariance term against a redundancy-reduction term \citep{zbontar2021barlow}. Trained encoders therefore do not perfectly align augmented views.

\begin{figure}[t]
  \centering
  \includegraphics[width=\columnwidth]{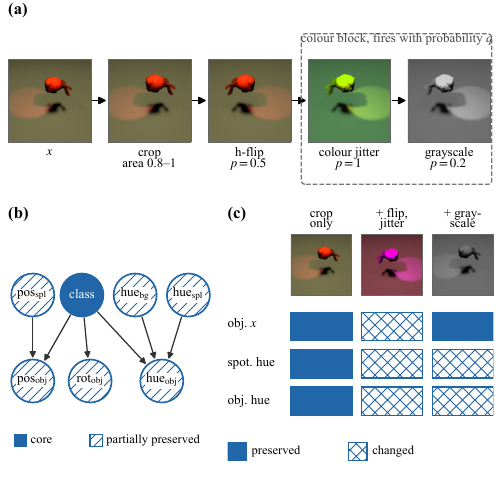}
\caption{Partially preserved factors in Causal3DIdent, on a Hare image.
(a) The SimCLR variant used throughout: crop and horizontal flip on every draw, then, with probability $q$, colour jitter followed by grayscale ($p=0.2$).
(b) The causal graph of the Hare and Dragon classes: the class is preserved by every draw; every other factor shown is partially preserved.
(c) Three draws on the same image: each factor is preserved by some draws and changed by others.}
  \label{fig:concept}
\end{figure}

Practical policies also do not preserve the factors that should reasonably be termed content. Consider a scene in which a spotlight lights an object, so that the light's hue partly determines the object's hue (\cref{fig:concept}). A causal representation should store the object's position, the light's hue and the object's hue separately, so that one can ask how the object would look under another light. Yet SimCLR's crops move the object on some draws and not on others, and its colour jitter changes both hues on most draws but not all. Under this policy, nine of the ten factors of Causal3DIdent \citep{vonkugelgen2021self} are preserved only some of the time (\cref{sec:motivation}). This leaves open what self-supervised learning recovers in practice: \begin{quote}
    \emph{What happens to factors that augmentations sometimes preserve, when the objective doesn't impose perfect alignment of augmented views? Does the encoder learn them, how are they represented?}
    \end{quote}

These questions matter for causal representation learning \citep{felekis2026causal, duffy2026unsupervised, scholkopf2021toward}, where the goal is to learn and represent causal factors in such a manner that enables faithful inferences about the impact of interventions as well as counterfactual queries. There has recently been an increase in using augmentations to learn causal factors for causal representations: as interventions on the factors they change \citep{mitrovic2021relic}, to identify content and style blocks \citep{vonkugelgen2021self, eastwood2023self, yao2024multiview}, or to separate causal from non-causal features \citep{liu2025tact}. We show that unless a factor is preserved by every augmentation, which in general requires knowing the causal structure in advance, how strongly it is encoded is determined by two things: how far apart the encoder leaves augmented views, and how often augmentations preserve the factor. If the factor is to be stored locally, in its own block, as it must be to carry causal meaning---so that one can intervene on it while holding the other factors fixed---the degree to which it can be represented is sharply bounded. This casts doubt on using augmentations to learn accurate causal representations when the causal structure is not known a priori.

Our main contributions are:
\begin{enumerate}
\item A model of augmentations in which each augmentation preserves its own subset of factors, so that factors preserved only some of the time are targets of recovery rather than style (\cref{sec:setting}).
\item A sharp bound for any representation: how differently it encodes a partially preserved factor under preserving and changing augmentations is at most the distance between augmented views divided by the probability of drawing one augmentation of each kind (\cref{thm:perfactor}).
\item For a factor stored locally, in its own block: exact alignment is impossible whenever changed views hide the factor (\cref{thm:exact}), and a derivation of a sharp lower bound on the distance between augmented views needed to read it from its block (\cref{thm:block}).
\item Experiments with SimCLR on Causal3DIdent showing that encoders retain partially preserved factors (\cref{sec:motivation}), respect both bounds, and ``pay'' about 15\% of the distance between their views for a single factor once it is stored locally (\cref{sec:tests}).
\end{enumerate}

\section{Problem Setting}
\label{sec:setting}

\paragraph{Partially preserving augmentations.}
Each observation $x\in\mathcal{X}$ is generated from latent factors $c=(c_1,\dots,c_n)\in\mathcal{C}\subseteq\R^n$ and exogenous variables $u\in\mathcal{U}$ as $x=f(c,u)$, with $c\sim p_c$ and $u\sim p_u$ independent and $f$ measurable. The factors may be statistically dependent, as they are when connected by a causal graph; $u$ collects everything else that affects the observation.
Augmentations $a\in A$ are drawn from a distribution $p_A$. Each augmentation has a \textit{context} $P(a)\subseteq\{1,\dots,n\}$, the factors it preserves. Given $(c,u)$ and $a$, the augmented latents are drawn as $(\ct,\ut)\sim p(\cdot\mid c,u,a)$, with $\ct_i=c_i$ almost surely for $i\in P(a)$ and $p(\ct_i\neq c_i\mid a)>0$ for $i\notin P(a)$; $u$ may change under every augmentation. The augmented view is $\xt=f(\ct,\ut)$.
For a factor $c_j$, let $\Ap=\{a: j\in P(a)\}$ and $\Am=A\setminus\Ap$ be the augmentations that preserve and change it, with probabilities $\pip=p_A(\Ap)$ and $\pim=1-\pip$. We call $c_j$ \emph{core} if $\pim=0$, \emph{always changed} if $\pip=0$, and \emph{partially preserved} if $0<\pip<1$.
The model of \citet{vonkugelgen2021self} is a special case in which every augmentation preserves a fixed set of content factors; a style factor that some augmentations preserve is partially preserved in our sense, and we treat it as a target of recovery.

A measurable encoder $g:\mathcal{X}\to\R^k$ receives only the augmented view. We write $\phi(a,c,u):=g\big(f(\ct,\ut)\big)$, $(\ct,\ut)\sim p(\cdot\mid c,u,a)$, for the representation of a view of $(c,u)$ generated by $a$; two views of the same observation use $a,a'$ drawn independently from $p_A$. Let
\begin{equation}
  \label{eq:slack}
  \varepsilon(\phi):=\E\,\big\|\phi(a,c,u)-\phi(a',c,u)\big\|^2
\end{equation}
be the average squared distance between the representations of two augmented views of the same observation. It is zero exactly when augmented views are perfectly aligned, and positive when they are not. It is the invariance term of VICReg \citep{bardes2022vicreg} and, for normalised representations, an affine function of the alignment term of InfoNCE \citep{wang2020understanding}; methods that prevent collapse by other means \citep{grill2020bootstrap, chen2021simsiam, zbontar2021barlow} also drive it down. Our results concern this quantity, independently of how collapse is prevented. Throughout, $\E\|\phi\|^2<\infty$.

\paragraph{Causal interpretation.}
\Citet{vonkugelgen2021self} read augmented views as counterfactuals under a soft intervention on style, which requires that content may cause style and not the reverse. Augmentations that fit this reading cannot be designed without the causal graph: in Causal3DIdent the spotlight hue causes the object hue, so an augmentation that changes the spotlight but keeps the object's colour changes a cause while keeping its effect. Our model drops this ordering. Each augmentation holds the factors it preserves at their observed values, as an intervention would, and changes the others, wherever they sit in the graph. The causal structure enters our results only through the dependence between factors.

\section{Partially Preserved Factors in Practice}
\label{sec:motivation}

We first ask: \emph{with a standard augmentation policy and the standard SimCLR loss, does a trained encoder encode factors that its augmentations do not always preserve?}

\paragraph{Data and encoders.} Causal3DIdent \citep{vonkugelgen2021self} renders one of seven object classes from ten factors: the object's position ($x$, $y$, depth), its three rotation angles, the position of a spotlight, and the hues of the object, the background and the spotlight. For two classes, Hare and Dragon, the generator makes the object's hue a function of the background and spotlight hues (\cref{fig:concept}b), so a view whose object hue was changed can still carry it through its causes; we call these the \emph{coupled} classes. In the other five, the \emph{anchored} classes, the object hue is fixed by the class, so this route is absent. We train ResNet18 encoders with an 8-dimensional output and the SimCLR loss under four policies: SimCLR's own; the SimCLR variant of \cref{fig:concept}a, which fires the colour block with probability $q$; a hue rotation that changes the three hues and nothing else; and RandAugment \citep{cubuk2020}. The full setup is in \cref{app:setup}.

\paragraph{Labelling preservation.} Each policy records the operations it applies on every draw and their parameters. A draw preserves $c_j$ if the shift it induces is below $\delta=0.2$ of the factor's spread. The shift is zero for operations that cannot move the factor (colour operations on positions, flips on hues); it has a closed form where the geometry is known (a crop or flip moves the apparent position by a known amount, colour jitter rotates a hue by its recorded shift, grayscale removes it); and, for the few pairs without a closed form, such as depth under a crop, it is read off a curve fitted with an oracle network trained to predict the factors from clean images. We checked the closed forms on synthetic scenes in which the true shift is known (\cref{app:preservation}). \Cref{thm:perfactor} holds for any partition of the augmentations, so a labelling error can make a test less sharp but cannot create a violation. The threshold $\delta$, like the $R^2\ge0.25$ cut-off used below, only makes the check concrete; changing it does not change the conclusions (\cref{app:delta}).

\begin{figure}[t]
  \centering
  \includegraphics[width=\columnwidth]{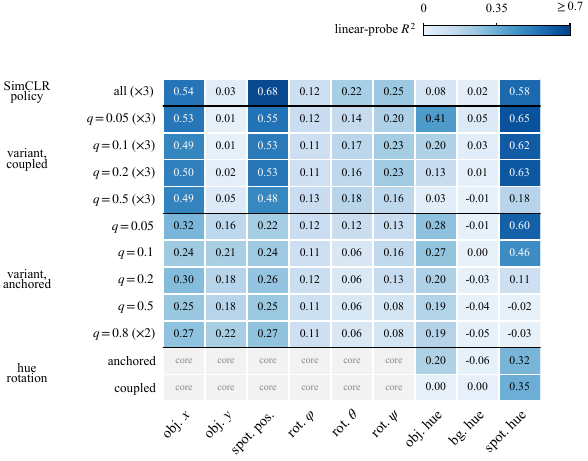}
  \caption{\textbf{Do SimCLR encoders keep factors that their augmentations sometimes change?} Yes. Each cell is how well one factor can be linearly decoded (held-out $R^2$) from encoders trained with that policy (mean over the encoders in brackets). Every non-grey cell is a factor the policy preserves on some draws and changes on others; dark cells are factors the encoder keeps although content--style theory classes them as style. Grey: preserved on every draw.}
  \label{fig:retention-heatmap}
\end{figure}

\paragraph{Answer.} Yes. Under both SimCLR policies, nine of the ten factors are partially preserved; only depth, which every crop changes, is always changed. Under hue rotation only the three hues are partially preserved, and under RandAugment seven factors are. Trained encoders keep many of them (\cref{fig:retention-heatmap}): the spotlight hue is decoded at $R^2=0.46$--$0.65$ when the colour block is rare ($q\le0.1$), and at $R^2\approx0.33$ under hue rotation, which changes it on 45\% of draws. Across the 24 encoders trained with SimCLR alone, 68 of 201 probed factor--encoder pairs reach $R^2\ge0.25$, from 2 of 18 at $q=0.8$ to 18 of 44 at $q=0.05$. Retention is also selective: at the same preservation frequency some factors are kept and others discarded. These are factors that content--style identifiable results would treat as style, yet the encoders keep them.

\section{Results}

\subsection{A General Alignment Bound}
\label{sec:perfactor}

We first consider a representation of any form and ask how it can encode a single partially preserved factor $c_j$. To do so without committing to a particular probe, we use the conditional means
\begin{equation}
  \label{eq:condmeans}
  m^{\pm}_j(c_j):=\E\big[\phi(a,c,u)\,\big|\,c_j,\ a\in A^{\pm}_j\big],
\end{equation}
the part of the representation that is a function of $c_j$, computed separately over the augmentations that preserve ($+$) and change ($-$) it. Comparing them asks whether the encoding of $c_j$ depends on whether $c_j$ was kept. We measure how much a function $m$ of $c_j$ varies by $\Var[m]:=\E\|m(c_j)-\E\,m(c_j)\|^2$, and compare the two encodings through $\Var[\mpj-\mmj]$, which ignores a constant offset between them and counts only differences that vary with $c_j$.

\begin{theorem}[Per-factor alignment bound]
  \label{thm:perfactor}
  For any representation and any partially preserved factor $c_j$,
  \begin{align}
    \Var\big[\mpj-\mmj\big] &\le \frac{\varepsilon(\phi)}{2\pip\pim}, \label{eq:perfactor}\\
    \sqrt{\Var[\mpj]} &\le \sqrt{\frac{\varepsilon(\phi)}{2\pip\pim}}+\sqrt{\Var[\mmj]}. \label{eq:retention}
  \end{align}
\end{theorem}

The proof restricts $\varepsilon$ to pairs of one preserving and one changing view, which occur with probability $2\pip\pim$, and applies Jensen's inequality given $c_j$ (\cref{app:proof-perfactor}). \Cref{thm:perfactor} sets an exchange rate between how far apart augmented views are and how differently a factor can be encoded in views that keep it and views that change it. It answers the questions of the introduction in three ways.
\emph{(i) Perfect alignment recovers the content--style picture.} At $\varepsilon=0$, $\mpj=\mmj$: whatever the representation stores about $c_j$ must also be present in views that changed it, and if those views carry nothing about $c_j$, it is discarded as style.
\emph{(ii) When augmented views are not perfectly aligned, partially preserved factors are rationed rather than discarded.} By \eqref{eq:retention}, the encoder can retain $c_j$ in preserving views up to $\sqrt{\varepsilon/(2\pip\pim)}$ beyond what changed views carry, so the content--style dichotomy becomes a continuum governed by how far from perfectly aligned the views are.
\emph{(iii) The ration is set by the policy, not by the factor's causal role.} The augmentations enter only through $2\pip\pim$: the budget is smallest for factors preserved half the time and grows without bound as a factor becomes core. Whether a causal factor survives training is thus decided by how often the policy happens to preserve it, which is chosen without knowing the graph.
Causal structure enters through $\Var[\mmj]$: a changed view can still carry $c_j$ through its causes or effects, as the object hue carries the spotlight hue in the coupled classes. The bound is sharp: it is attained by an encoder that stores $c_j$ in views that preserve it and outputs a fixed vector, the average of those representations, in views that change it (\cref{app:proof-sharp}). Such an encoder spends all of $\varepsilon$ on $c_j$; an encoder whose views also differ in other factors reaches only part of the budget.

\begin{figure*}[t]
\centering
\includegraphics[width=\linewidth]{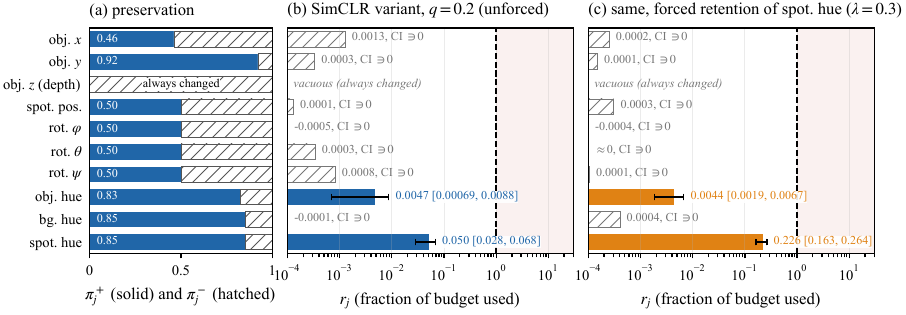}
\caption{\textbf{Testing the bound of \cref{thm:perfactor}.} Bars in (b) and (c) show the fraction $r_j$ of the budget each factor uses; the theorem forbids the shaded region beyond 1. Filled bars are tests whose interval excludes 0; hatched bars are not distinguishable from 0. An unforced SimCLR encoder (b) and one forced to retain the spotlight hue (c) both stay below 25\% of the budget. (a) How often the policy preserves (solid) or changes (hatched) each factor; the same for both encoders. SimCLR variant, $q=0.2$, coupled classes.}
\label{fig:t41bars}
\end{figure*}

\subsection{The Cost of a Local Causal Factor}
\label{sec:blocks}
\label{sec:block}

A causal representation should do more than retain $c_j$: it should store $c_j$ in its own block, in the same form whenever it is visible, so that intervening on $c_j$ amounts to editing that block while leaving the others fixed. This is the block-identifiability target of causal representation learning \citep{vonkugelgen2021self, yao2024multiview}; we adapt it to partial preservation by requiring it only in views that preserve $c_j$. Let $\{Z_0,Z_1,\dots,Z_K\}$ partition the coordinates $\{1,\dots,k\}$, with $Z_0$ an optional residual block, and write $\phi_r$ for the coordinates in $Z_r$.

\begin{definition}[Local factor]
  \label{def:local}
  A factor $c_j$ is \emph{local} if there is a block $\sigma_j\in\{1,\dots,K\}$ and injective measurable map $\psi_j$, with measurable inverse on its image, such that $\phi_{\sigma_j}(a,c,u)=\psi_j(c_j)$ almost surely, for almost every $a\in\Ap$.
\end{definition}

A local factor is read out of one block by one map $\psi_j^{-1}$, whichever preserving augmentation produced the view. This turns retention into recovery: the block must determine $c_j$ in every preserving view, while augmentation alignment pulls it towards the representation of views in which $c_j$ was changed. The two conflict when changed views hide the factor's original value.

\begin{definition}[Ambiguity]
  \label{def:ambiguity}
  An augmentation $a\in\Am$ is \emph{ambiguous} for $c_j$ if no measurable $q:\mathcal{X}\to\mathcal{C}_j$ satisfies $q(\xt)=c_j$ almost surely for the views $\xt$ generated by $a$.
\end{definition}

Grayscale, for example, is ambiguous for every hue. An ambiguous view may still carry partial information about $c_j$, directly or through factors that depend on it.

\begin{theorem}[Exact alignment excludes local factors]
  \label{thm:exact}
  Let $c_j$ be partially preserved and local, and let the augmentations in $\Am$ that are ambiguous for $c_j$ have positive probability. Then $\varepsilon(\phi)>0$.
\end{theorem}

If $\varepsilon(\phi)=0$, a preserving and an ambiguous changing view of the same observation have the same representation, so the block $\sigma_j$ of the changing view determines $c_j$, contradicting ambiguity (\cref{app:proof-exact}). The theorem concerns $\varepsilon$ of the whole representation, which standard objectives minimise over all pairs of views; it does not apply to objectives that align each block only on views that preserve its factor, which require knowing which augmentation generated each view \citep{xiao2021should, eastwood2023self, yao2024multiview}.

To quantify the cost when $\varepsilon>0$, let $v>0$ be the \emph{read-out strength}, a lower bound on how much the designated block varies with $c_j$, $\Var[\psi_j(c_j)]\ge v$. Let the \emph{leakage} $\Delta_j$ be the largest amount by which any other block, or any block of a changed view, varies with $c_j$ on average:
\begin{equation}
  \label{eq:leakage}
  \Delta_j:=\operatorname*{ess\,sup}_{(a,r)\in N_j}\ \Var\big[\E[\phi_r(a,c,u)\mid c_j]\big],
\end{equation}
where $N_j:=\big(\Am\times\{0,\dots,K\}\big)\cup\big(\Ap\times(\{0,\dots,K\}\setminus\{\sigma_j\})\big)$ are the augmentation--block pairs not designated for $c_j$, and the essential supremum is the supremum over all but a probability-zero set of these pairs.

\begin{theorem}[Cost of a local factor]
  \label{thm:block}
  Let $c_j$ be partially preserved and local, with read-out strength $v$ and leakage $\Delta_j$. Then
  \begin{equation}
    \label{eq:block}
    \varepsilon(\phi)\ \ge\ 2\pip\pim\big(\sqrt{v}-\sqrt{\Delta_j}\big)_+^2,
  \end{equation}
  where $(x)_+:=\max\{x,0\}$. The bound is sharp.
\end{theorem}

\Cref{thm:block} is the price of a local causal factor. Storing $c_j$ in its own block with strength $v$ costs $\varepsilon$ in proportion to $\pip\pim$, and only signal about $c_j$ that the block still carries in views that changed $c_j$ can offset that cost. Locality does not rule this signal out, but ambiguity limits it: the block can carry $c_j$ in a changed view only to the extent that the view still reveals $c_j$. The more faithfully a representation stores a partially preserved causal factor in its own block, the further from perfectly aligned it must leave augmented views, and at the $\varepsilon$ that trained encoders reach, how strongly such a factor can be represented is sharply bounded. Causal structure enters through $\Delta_j$: a changed view can still reveal $c_j$ through its causes or effects. The bound is sharp: equality holds when changed views carry a copy of the block shrunk toward its mean by a factor $t\in[0,1]$, so that $\Delta_j=t^2v$ and $\varepsilon=2\pip\pim(1-t)^2v$ (\cref{app:block-sharp}). Leakage lowers the cost only by making changed views resemble preserving ones.

\paragraph{Unstable blocks cost more.} Locality asks that $c_j$ sit in the same block, with the same encoding, in every preserving view. Suppose instead that the block may depend on the preserving augmentation, and let $\kappa_j$ be the probability that two preserving views store $c_j$ in different blocks and $\chi_j$ the mean squared difference between their encodings when they use the same block. Then (\cref{thm:block-general})
\begin{equation*}
  \begin{aligned}
  \varepsilon(\phi)\ \ge\ {}&2\pip\big(\pim+\pip\kappa_j\big)\big(\sqrt{v}-\sqrt{\Delta_j}\big)_+^2\\
  &+(\pip)^2(1-\kappa_j)\,\chi_j .
  \end{aligned}
\end{equation*}
A pair of preserving views that use different blocks costs twice as much as a pair of one preserving and one changing view, because both blocks disagree, and a varying encoding adds a further cost. A factor that moves between blocks is thus charged more than a local one with the same $v$ and $\Delta_j$: relaxing locality never lowers the bound. Leakage into other blocks of preserving views now also plays a role: a pair of preserving views that store $c_j$ in different blocks is cheaper if each view also carries $c_j$ in the other's block.

\begin{figure*}[t]
\centering
\includegraphics[width=\textwidth]{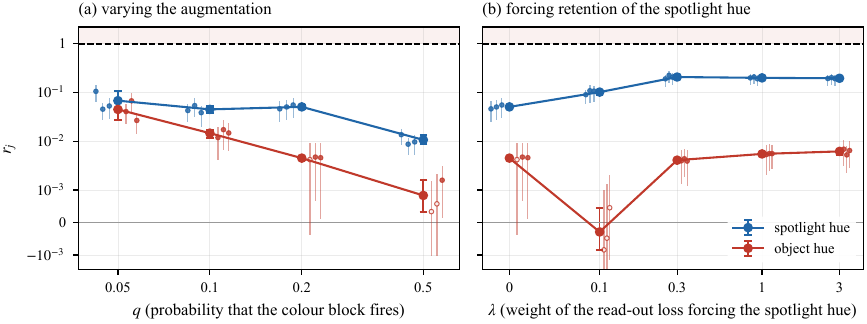}
\caption{\textbf{What moves an encoder toward the bound of \cref{thm:perfactor}?} Fraction $r_j$ of the budget used by the spotlight hue (blue) and object hue (red). (a) Changing the hues more often (larger $q$) lowers $r_j$. (b) Forcing the spotlight hue to be kept raises $r_j$ to about 0.2, then plateaus as the encoder pays with a larger $\varepsilon$; the object hue, not forced, stays near zero (estimates may dip slightly below zero). Large markers: means over three seeds; small markers: single seeds with 95\% intervals. Symmetric-log axis.}
\label{fig:levers}
\end{figure*}

\section{Experiments}
\label{sec:tests}

The theory makes three predictions about trained encoders, which we test with SimCLR on Causal3DIdent as three research questions (RQs).
\begin{itemize}
\item \textbf{RQ1.} Do trained encoders respect the per-factor bound of \cref{thm:perfactor}, and if so, how tight is the bound?
\item \textbf{RQ2.} Is retention of a partially preserved factor governed by $\varepsilon$ and by how often the factor is preserved, as \cref{thm:perfactor} implies?
\item \textbf{RQ3.} If an encoder does store a causal factor locally, does \cref{thm:block} impose a tight bound?
\end{itemize}

\begin{figure}[!b]
\centering
\includegraphics[width=\columnwidth]{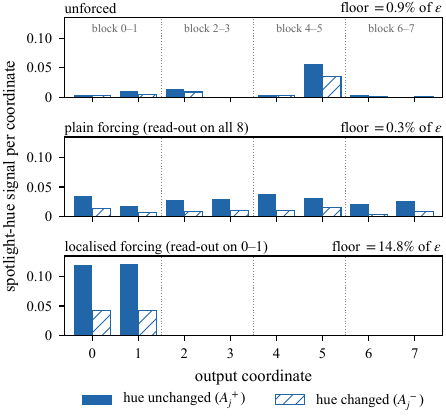}
\caption{\textbf{Testing \cref{thm:block}: how costly is it to store a factor locally?} Bars: how much each output coordinate varies with the spotlight hue, on views that kept (solid) or changed (hatched) it; dotted lines separate the blocks. Unforced and plain-forced encoders spread the hue across coordinates, so pay under 1\% of their $\varepsilon$; an encoder that stores it in block 0--1 pays 14.8\% of its $\varepsilon$.}
\label{fig:t46}
\end{figure}

\begin{figure*}[t]
\centering
\includegraphics[width=\textwidth]{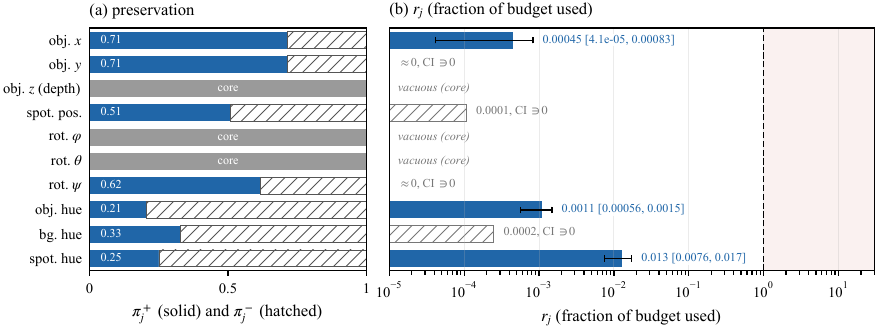}
\caption{\textbf{Does the bound of \cref{thm:perfactor} hold beyond SimCLR's policy?} Yes. RandAugment ($M=28$) changes factors through different operations: (a) it changes the hues on most draws and the positions on about a third to a half. (b) Fraction $r_j$ of the budget used; conventions as in \cref{fig:t41bars}. Every factor stays far below the bound, using at most 1.3\% of the budget.}
\label{fig:t41-ra}
\end{figure*}

\paragraph{Setup.} We use the encoders and policies of \cref{sec:motivation}, with RandAugment at magnitude $M=28$, and measure everything on the unit-norm 8-dimensional output that the loss sees. We estimate $\varepsilon$ from held-out images and the conditional means by binning $c_j$; their variances use a split-half estimator that is unbiased, so it can be slightly negative when the true value is zero. We report the fraction of the \cref{thm:perfactor} budget used, $r_j:=\Var[\mpj-\mmj]/\big(\varepsilon/(2\pip\pim)\big)$, which the theorem bounds by 1, and call a test non-vacuous when the lower 95\% confidence limit of $\Var[\mpj-\mmj]$ is above zero. Details are in \cref{app:setup}.

\paragraph{Forcing.} Forcing is not a proposed method but an intervention on the encoder that places it in the regimes the theory describes. \emph{Forced retention} adds to the SimCLR loss a read-out of the true spotlight hue from all 8 coordinates, with weight $\lambda$: the encoder keeps the factor strongly, but anywhere (RQ2). \emph{Localised forcing} restricts that read-out to coordinates 0--1: the encoder stores the factor in one block, the form a causal representation would take. This simulates having succeeded at learning a local causal factor, and asks what \cref{thm:block} then charges (RQ3).

\begin{table}[t]
\centering
\small
\setlength{\tabcolsep}{3.5pt}
\caption{\textbf{Does any encoder exceed the bound of \cref{thm:perfactor}?} No. A cell is one partially preserved factor in one encoder; ``Viol.'': cells with $r_j>1$; ``Non-vac.'': cells whose interval for $\Var[\mpj-\mmj]$ excludes zero. Policies and settings: \cref{tab:policies}. Localised forcing has 64 cells, not 72 (\cref{app:tests-notes}).}
\label{tab:designs}
\resizebox{\linewidth}{!}{%
  \begin{tabular}{@{}lrrrrrr@{}}
\toprule
Design & Encoders & Seeds & Cells & Viol. & Non-vac. & $\max r_j$\\
\midrule
SimCLR variant, coupled, $q=0.05$--$0.5$ & 12 & 3 & 108 & 0 & 28 & 0.106\\
SimCLR variant, anchored, $q=0.05$--$0.8$ & 6 & 1--2 & 54 & 0 & 9 & 0.043\\
Hue rotation only & 2 & 1 & 6 & 0 & 1 & 0.085\\
Unmodified SimCLR policy & 3 & 3 & 27 & 0 & 14 & 0.015\\
RandAugment, $M=28$ & 1 & 1 & 7 & 0 & 3 & 0.013\\
Forced retention, $\lambda=0.1$--$3$ & 12 & 3 & 108 & 0 & 23 & 0.226\\
Localised forcing (block 0--1) & 8 & 2 & 64 & 0 & 18 & 0.230\\
\midrule
\textbf{All} & \textbf{47} & & \textbf{394} & \textbf{0} & \textbf{97} & \textbf{0.230}\\
\bottomrule
\end{tabular}
}
\end{table}

\subsection{RQ1 and RQ2: the per-factor bound}
\label{sec:t41}

\paragraph{RQ1: the bound holds, with room to spare.} Across 374 factor--encoder pairs from 44 encoders, including forced ones, no estimate exceeds the bound, 96 tests are non-vacuous, and the largest fraction of the budget used is 23\% (\cref{tab:designs}). \Cref{fig:t41bars} shows two encoders factor by factor. The budget is not saturated because $\varepsilon$ also pays for pairs of views that differ in other factors, and for variation of the representation that does not depend on $c_j$.

\paragraph{Beyond SimCLR's policy.} RandAugment changes factors through different operations: at $M=28$ it changes the hues on 67--79\% of draws and the positions on 29--49\%. Its encoder still retains six of its seven partially preserved factors at $R^2\ge0.25$, and its three non-vacuous tests use at most 1.3\% of the budget (\cref{fig:t41-ra}).

\paragraph{RQ2: retention is rationed.} \Cref{fig:levers} varies the two things the bound depends on. Firing the colour block more often (\cref{fig:levers}a) changes the spotlight hue on more draws and shrinks its budget, but the encoder encodes it less differently, and $r_j$ falls from about 0.07 to 0.01. Forcing retention of the spotlight hue (\cref{fig:levers}b) raises its decodability from $R^2=0.63$ to $0.94$ and $r_j$ from 0.05 to about 0.2, where it plateaus: the encoder pays for retention with views further from aligned, as $\varepsilon$ rises from 0.026 to about 0.065. Retention is thus bought with $\varepsilon$, at the rate the theorem sets.

\subsection{RQ3: the cost of a local factor}
\label{sec:t46}

We split the 8 output coordinates into four blocks of two, the smallest block that holds an angle, and measure for each block how much it varies with the spotlight hue on preserving and changing views. This gives $v$ for the designated block and $\Delta_j$ as the largest signal elsewhere, and hence the floor of \cref{thm:block}, which we report as a fraction of $\varepsilon$ (details in \cref{app:t45}).

\paragraph{Encoders that are not local pay almost nothing.} For every encoder trained with SimCLR, the floor is at most 2.6\% of $\varepsilon$, even for the block that maximises it. The encoders keep the factor but spread it over several coordinates (\cref{fig:t46}, top), and changing views still carry much of it, so \cref{thm:block} charges for little. Forcing retention from all coordinates spreads it further (middle; floor at most 1.4\%).

\paragraph{A local factor costs a substantial part of $\varepsilon$.} With the read-out restricted to block 0--1, the spotlight hue is stored there and nowhere else: other blocks carry at most 0.0003, against $v=0.22$--$0.24$ (\cref{fig:t46}, bottom). The floor rises to 14--16\% of $\varepsilon$ in every seed, for this single factor (8--10\% when a heavy penalty on leakage damages retention), and never exceeds $\varepsilon$. These runs tested predictions written before training; four held, and a guess that a heavy penalty on leakage would raise $\varepsilon$ did not (\cref{app:prereg}). The floor is not higher because SimCLR's changing views do not hide the hue: the block keeps about a third of its signal on changing views, which \cref{thm:block} subtracts. By \cref{thm:exact}, augmentations that hide a factor whenever they change it would raise the cost further.

\section{Related Work}
\label{sec:related}

\paragraph{Using augmentation structure.}
What a contrastive representation learns depends on its views; the structure of the augmentations is therefore central, and much work focuses on its design and use. \citet{tian2020makes} argue that views should share only the information relevant to the downstream task, and design augmentations that reduce the mutual information between views. Other methods use the augmentation applied to each view during training: \citet{xiao2021should} train embedding spaces that are each invariant to all but one augmentation, so that the factors an augmentation changes are not discarded, and equivariant methods predict the augmentation or condition on its parameters \citep{dangovski2022equivariant, garrido2023sie}. Standard training does not use this information \citep{chen2020simple, he2020momentum, grill2020bootstrap, bardes2022vicreg}: a single encoder is trained on all pairs of views, the factors shared by a pair change from pair to pair, and the augmentation applied to each view is not observed. In this work, we ask what can be recovered in this setting.

\paragraph{Identifiability from multiple views.}
Multi-view identifiability results model pairs of views generated from related latent factors and identify these factors from the pairs \citep{gresele2019incomplete, shu2020weakly, locatello2020weakly, zimmermann2021contrastive, daunhawer2023identifiability}. For augmentations, \citet{vonkugelgen2021self} prove that a single encoder identifies the content, the factors that every augmentation preserves, in a designated block. Later work proves identifiability of factors that augmentations change by adding structure. For example, \citet{ahuja2022weakly} learn from sparse perturbations of dependent latents, provided that every block is perturbed. \citet{eastwood2023self} add style spaces that are each invariant to all but one augmentation. \citet{yao2024multiview} identify the information shared by any subset of views, with one encoder per view. \citet{rusak2024contrastive} let every factor change in every pair by a factor-dependent amount and modify the contrastive objective accordingly. Our results complement these: we use the same view-based model of augmentations, but bound what alignment permits when augmented views are not perfectly aligned, instead of characterising the optimum of a specific objective. Since \cref{thm:perfactor} holds for any encoder, it also applies to encoders trained with structured objectives such as that of \citet{eastwood2023self}.

\paragraph{Causal interpretation.}
Augmentations are commonly read as interventions on the factors they change \citep{mitrovic2021relic, ilse2021selecting}. \citet{vonkugelgen2021self} interpret augmented views as counterfactuals under a soft intervention on style, which requires that content may cause style but not the reverse; \citet{eastwood2023self} keep this ordering and further assume that the style blocks do not cause each other. Other works constrain how views are generated instead: \citet{yao2024multiview} allow causal relations between all latents, and \citet{brehmer2022weakly} use pairs of observations before and after an intervention on a single variable. We keep the interventional reading, in which each augmentation holds the factors it preserves at their observed values and changes the others, but drop the ordering. Our results therefore concern the factors that augmentations change, which may cause each other and be caused by preserved factors, rather than the content at the root of the graph. The causal structure enters only through the dependence between factors, via $\Var[\mmj]$ in \cref{thm:perfactor} and the leakage $\Delta_j$ in \cref{thm:block}.

\section{Discussion}
\label{sec:discussion}

We asked what self-supervised learning does with factors that augmentations preserve only some of the time, as they do in practice. When augmented views are not perfectly aligned, such factors are neither kept like content nor discarded like style: \cref{thm:perfactor} rations them, at a rate set by how far apart the views are and by how often the policy preserves each factor, and trained SimCLR encoders retain them within that ration. Storing such a factor locally, in its own block, as causal representation learning requires, comes at a price: exact alignment is impossible when changed views hide the factor, and otherwise \cref{thm:block} sets a floor on $\varepsilon$ that a local factor must pay, which our localised encoders pay in substantial part.

For causal representation learning, these results caution against relying on augmentations to deliver causal factors. Which factors survive, and how locally they can be stored, is decided by preservation probabilities that are set by the policy, not by the causal role of the factors. A factor that every augmentation preserves escapes the constraints, so policies designed around a known causal structure could avoid them; but that structure is what causal representation learning sets out to learn. Where it is unknown, our bounds measure what a given policy permits, and $\pip$ and $\pim$ can be computed from the policy before training.

\section*{Impact Statement}
This paper analyses existing self-supervised objectives theoretically and on a synthetic dataset. Its main implication is theoretical: representations learned from augmentations should not be assumed to encode causal factors faithfully unless the augmentation policy reflects known causal structure. Conclusions drawn by interpreting or intervening on such representations may otherwise be unreliable. We do not foresee direct negative societal consequences.

\section*{AI Disclosure Statement} 
We used Claude Code with Opus 5.5 as a coding assistant. It implemented the training, measurement and estimation code, ran the experiments, and generated the figures and tables, following a protocol and set of predictions fixed by the authors before training. The authors checked all code outputs and take full responsibility for the results.

\section*{Acknowledgments}
This work is carried out under IRA Programme, project no.~FENG.02.01-IP.05-0006/23, financed by the FENG program 2021-2027, Priority FENG.02, Measure FENG.02.01., with the support of the FNP.

\bibliography{bib}

@inproceedings{liu2025tact,
  title     = {Test-Time Adaptation by Causal Trimming},
  author    = {Liu, Yingnan and Qiao, Rui and Lee, Mong Li and Hsu, Wynne},
  booktitle = {Advances in Neural Information Processing Systems},
  year      = {2025},
  note      = {arXiv:2510.11133}
}

@article{oord2018representation,
  author  = {A. van den Oord and Y. Li and O. Vinyals},
  title   = {Representation Learning with Contrastive Predictive Coding},
  journal = {arXiv preprint arXiv:1807.03748},
  year    = {2018}
}

@article{scholkopf2021toward,
  title={Toward causal representation learning},
  author={Sch{\"o}lkopf, Bernhard and Locatello, Francesco and Bauer, Stefan and Ke, Nan Rosemary and Kalchbrenner, Nal and Goyal, Anirudh and Bengio, Yoshua},
  journal={Proceedings of the IEEE},
  volume={109},
  number={5},
  pages={612--634},
  year={2021},
  publisher={IEEE}
}

@inproceedings{chen2020simple,
  author    = {T. Chen and S. Kornblith and M. Norouzi and G. Hinton},
  title     = {A Simple Framework for Contrastive Learning of Visual Representations},
  year      = {2020},
  pages     = {1597--1607},
  editor    = {Daum{\'e}, III, H. and A. Singh},
  booktitle = {Proceedings of the 37th International Conference on Machine Learning ({ICML} 2020)},
  series    = {Proceedings of Machine Learning Research},
  volume    = {119},
  publisher = {PMLR}
}

@inproceedings{he2020momentum,
  author    = {K. He and H. Fan and Y. Wu and S. Xie and R. Girshick},
  title     = {Momentum Contrast for Unsupervised Visual Representation Learning},
  year      = {2020},
  pages     = {9729--9738},
  booktitle = {Proceedings of the {IEEE/CVF} Conference on Computer Vision and Pattern Recognition ({CVPR} 2020)},
  publisher = {IEEE}
}

@inproceedings{grill2020bootstrap,
  author    = {J.-B. Grill and F. Strub and F. Altch{\'e} and C. Tallec and P. Richemond and E. Buchatskaya and C. Doersch and B. {Avila Pires} and Z. Guo and M. {Gheshlaghi Azar} and B. Piot and K. Kavukcuoglu and R. Munos and M. Valko},
  title     = {Bootstrap Your Own Latent -- {A} New Approach to Self-Supervised Learning},
  year      = {2020},
  pages     = {21271--21284},
  editor    = {H. Larochelle and M. Ranzato and R. Hadsell and M. F. Balcan and H. Lin},
  booktitle = {Advances in Neural Information Processing Systems ({NeurIPS} 2020)},
  volume    = {33},
  publisher = {Curran Associates, Inc.}
}

@inproceedings{bardes2022vicreg,
  author    = {A. Bardes and J. Ponce and Y. LeCun},
  title     = {{VICReg}: Variance-Invariance-Covariance Regularization for Self-Supervised Learning},
  year      = {2022},
  booktitle = {International Conference on Learning Representations ({ICLR} 2022)}
}

@inproceedings{locatello2020weakly,
  author    = {F. Locatello and B. Poole and G. R{\"a}tsch and B. Sch{\"o}lkopf and O. Bachem and M. Tschannen},
  title     = {Weakly-Supervised Disentanglement Without Compromises},
  year      = {2020},
  pages     = {6348--6359},
  editor    = {Daum{\'e}, III, H. and A. Singh},
  booktitle = {Proceedings of the 37th International Conference on Machine Learning ({ICML} 2020)},
  series    = {Proceedings of Machine Learning Research},
  volume    = {119},
  publisher = {PMLR}
}

@inproceedings{zimmermann2021contrastive,
  author    = {R. S. Zimmermann and Y. Sharma and S. Schneider and M. Bethge and W. Brendel},
  title     = {Contrastive Learning Inverts the Data Generating Process},
  year      = {2021},
  pages     = {12979--12990},
  editor    = {M. Meila and T. Zhang},
  booktitle = {Proceedings of the 38th International Conference on Machine Learning ({ICML} 2021)},
  series    = {Proceedings of Machine Learning Research},
  volume    = {139},
  publisher = {PMLR}
}

@inproceedings{vonkugelgen2021self,
  author    = {J. von K{\"u}gelgen and Y. Sharma and L. Gresele and W. Brendel and B. Sch{\"o}lkopf and M. Besserve and F. Locatello},
  title     = {Self-Supervised Learning with Data Augmentations Provably Isolates Content from Style},
  year      = {2021},
  pages     = {16451--16467},
  editor    = {M. Ranzato and A. Beygelzimer and Y. Dauphin and P. S. Liang and J. {Wortman Vaughan}},
  booktitle = {Advances in Neural Information Processing Systems ({NeurIPS} 2021)},
  volume    = {34},
  publisher = {Curran Associates, Inc.}
}

@inproceedings{daunhawer2023identifiability,
  author    = {I. Daunhawer and A. Bizeul and E. Palumbo and A. Marx and J. E. Vogt},
  title     = {Identifiability Results for Multimodal Contrastive Learning},
  year      = {2023},
  booktitle = {International Conference on Learning Representations ({ICLR} 2023)}
}

@inproceedings{yao2024multiview,
  author    = {D. Yao and D. Xu and S. Lachapelle and S. Magliacane and P. Taslakian and G. Martius and J. von K{\"u}gelgen and F. Locatello},
  title     = {Multi-View Causal Representation Learning with Partial Observability},
  year      = {2024},
  booktitle = {International Conference on Learning Representations ({ICLR} 2024)}
}

@inproceedings{wang2020understanding,
  author    = {T. Wang and P. Isola},
  title     = {Understanding Contrastive Representation Learning through Alignment and Uniformity on the Hypersphere},
  year      = {2020},
  pages     = {9929--9939},
  editor    = {Daum{\'e}, III, H. and A. Singh},
  booktitle = {Proceedings of the 37th International Conference on Machine Learning ({ICML} 2020)},
  series    = {Proceedings of Machine Learning Research},
  volume    = {119},
  publisher = {PMLR}
}

@inproceedings{chen2021simsiam,
  author    = {X. Chen and K. He},
  title     = {Exploring Simple {S}iamese Representation Learning},
  year      = {2021},
  pages     = {15750--15758},
  booktitle = {Proceedings of the {IEEE/CVF} Conference on Computer Vision and Pattern Recognition ({CVPR} 2021)},
  publisher = {IEEE}
}

@inproceedings{zbontar2021barlow,
  author    = {J. Zbontar and L. Jing and I. Misra and Y. LeCun and S. Deny},
  title     = {Barlow Twins: Self-Supervised Learning via Redundancy Reduction},
  year      = {2021},
  pages     = {12310--12320},
  editor    = {M. Meila and T. Zhang},
  booktitle = {Proceedings of the 38th International Conference on Machine Learning ({ICML} 2021)},
  series    = {Proceedings of Machine Learning Research},
  volume    = {139},
  publisher = {PMLR}
}

@inproceedings{tian2020makes,
  author    = {Y. Tian and C. Sun and B. Poole and D. Krishnan and C. Schmid and P. Isola},
  title     = {What Makes for Good Views for Contrastive Learning?},
  year      = {2020},
  pages     = {6827--6839},
  editor    = {H. Larochelle and M. Ranzato and R. Hadsell and M. F. Balcan and H. Lin},
  booktitle = {Advances in Neural Information Processing Systems ({NeurIPS} 2020)},
  volume    = {33},
  publisher = {Curran Associates, Inc.}
}

@inproceedings{xiao2021should,
  author    = {T. Xiao and X. Wang and A. A. Efros and T. Darrell},
  title     = {What Should Not Be Contrastive in Contrastive Learning},
  year      = {2021},
  booktitle = {International Conference on Learning Representations ({ICLR} 2021)}
}

@article{eastwood2023self,
  author  = {C. Eastwood and J. von K{\"u}gelgen and L. Ericsson and D. Bouchacourt and P. Vincent and B. Sch{\"o}lkopf and M. Ibrahim},
  title   = {Self-Supervised Disentanglement by Leveraging Structure in Data Augmentations},
  journal = {arXiv preprint arXiv:2311.08815},
  year    = {2023}
}

@article{rusak2024contrastive,
  author  = {E. Rusak and P. Reizinger and A. Juhos and O. Bringmann and R. S. Zimmermann and W. Brendel},
  title   = {Contrastive Learning: Reducing the Gap Between Theory and Practice},
  journal = {arXiv preprint arXiv:2407.00143},
  year    = {2024}
}

@inproceedings{ilse2021selecting,
  author    = {M. Ilse and J. M. Tomczak and P. Forr{\'e}},
  title     = {Selecting Data Augmentation for Simulating Interventions},
  booktitle = {Proceedings of the 38th International Conference on Machine Learning ({ICML} 2021)},
  pages     = {4555--4562},
  year      = {2021}
}

@inproceedings{mitrovic2021relic,
  author    = {J. Mitrovic and B. McWilliams and J. C. Walker and L. H. Buesing and C. Blundell},
  title     = {Representation Learning via Invariant Causal Mechanisms},
  booktitle = {International Conference on Learning Representations ({ICLR} 2021)},
  year      = {2021}
}

@inproceedings{garrido2023sie,
  author    = {Q. Garrido and L. Najman and Y. LeCun},
  title     = {Self-Supervised Learning of Split Invariant Equivariant Representations},
  booktitle = {Proceedings of the 40th International Conference on Machine Learning ({ICML} 2023)},
  year      = {2023}
}

@inproceedings{dangovski2022equivariant,
  author    = {R. Dangovski and L. Jing and C. Loh and S. Han and A. Srivastava and B. Cheung and P. Agrawal and M. Solja{\v{c}}i{\'c}},
  title     = {Equivariant Contrastive Learning},
  booktitle = {International Conference on Learning Representations ({ICLR} 2022)},
  year      = {2022}
}

@inproceedings{gresele2019incomplete,
  author    = {L. Gresele and P. K. Rubenstein and A. Mehrjou and F. Locatello and B. Sch{\"o}lkopf},
  title     = {The Incomplete {R}osetta Stone Problem: Identifiability Results for Multi-View Nonlinear {ICA}},
  year      = {2019},
  booktitle = {Proceedings of the 35th Conference on Uncertainty in Artificial Intelligence ({UAI} 2019)}
}

@inproceedings{shu2020weakly,
  author    = {R. Shu and Y. Chen and A. Kumar and S. Ermon and B. Poole},
  title     = {Weakly Supervised Disentanglement with Guarantees},
  year      = {2020},
  booktitle = {International Conference on Learning Representations ({ICLR} 2020)}
}

@inproceedings{ahuja2022weakly,
  author    = {K. Ahuja and J. S. Hartford and Y. Bengio},
  title     = {Weakly Supervised Representation Learning with Sparse Perturbations},
  year      = {2022},
  pages     = {15516--15528},
  booktitle = {Advances in Neural Information Processing Systems ({NeurIPS} 2022)},
  volume    = {35},
  publisher = {Curran Associates, Inc.}
}

@inproceedings{brehmer2022weakly,
  author    = {J. Brehmer and P. {de Haan} and P. Lippe and T. Cohen},
  title     = {Weakly Supervised Causal Representation Learning},
  year      = {2022},
  booktitle = {Advances in Neural Information Processing Systems ({NeurIPS} 2022)},
  volume    = {35},
  publisher = {Curran Associates, Inc.}
}

@inproceedings{cubuk2020,
  author    = {E. D. Cubuk and B. Zoph and J. Shlens and Q. V. Le},
  title     = {{RandAugment}: Practical Automated Data Augmentation with a Reduced Search Space},
  year      = {2020},
  pages     = {3008--3017},
  booktitle = {Proceedings of the {IEEE/CVF} Conference on Computer Vision and Pattern Recognition Workshops ({CVPRW} 2020)},
  publisher = {IEEE}
}

@inproceedings{he2016,
  author    = {K. He and X. Zhang and S. Ren and J. Sun},
  title     = {Deep Residual Learning for Image Recognition},
  year      = {2016},
  pages     = {770--778},
  booktitle = {Proceedings of the {IEEE} Conference on Computer Vision and Pattern Recognition ({CVPR} 2016)},
  publisher = {IEEE}
}

@article{corcoll2026contrastive,
  title={Contrastive representations of structured treatments},
  author={Corcoll, Oriol and Vlontzos, Athanasios and O'Riordan, Michael and Gilligan-Lee, Ciar{\'a}n M},
  journal={npj Artificial Intelligence},
  volume={2},
  number={1},
  pages={49},
  year={2026},
  publisher={Nature Publishing Group UK, London}
}

@article{felekis2026causal,
  title={Causal Representation Learning for Generalisable Recommendation},
  author={Felekis, Yorgos and O'Riordan, Michael and Corcoll, Oriol and Gilligan-Lee, Ciar{\'a}n M},
  journal={arXiv preprint arXiv:2605.27043},
  year={2026}
}

@article{duffy2026unsupervised,
  title={Unsupervised learning of physical concepts via causal representation learning},
  author={Duffy, Callum and Fredriksson, Carl and O'Riordan, Michael and Gilligan-Lee, Ciar{\'a}n M},
  journal={arXiv preprint arXiv:2611.36683},
  year={2026}
}

@inproceedings{tingey2021contrastive,
  title={Contrastive embedding of structured space for {B}ayesian optimization},
  author={Tingey, Josh and Gilligan-Lee, Ciar{\'a}n Mark and Dai, Zhenwen},
  booktitle={Fifth Workshop on Meta-Learning at the Conference on Neural Information Processing Systems},
  year={2021}
}
\bibliographystyle{icml2026}

\newpage
\appendix
\onecolumn

\section{Proof of \cref{thm:perfactor}}
\label{app:proof-perfactor}
 
The latent spaces $\mathcal{C}$ and $\mathcal{U}$ and the set of augmentations $A$ are not constrained to be finite, so we write $\varepsilon(\phi)$ and the conditional means as expectations, not sums. Throughout the appendix, unless otherwise stated, expectations are taken over $(c,u)\sim p_c\, p_u$, over $a,a'$ sampled independently from $p_A$, and over the two independent augmentation draws $(\ct,\ut)\sim p(\cdot\mid c,u,a)$ and $(\ct',\ut')\sim p(\cdot\mid c,u,a')$ that generate the two views. Since $\E\|\phi\|^2<\infty$, all expectations are finite. Since $a$ is sampled independently of $(c,u)$, conditioning on $a\in\Ap$ or on $a\in\Am$ does not change the distribution of $(c,u)$. In particular, in \eqref{eq:condmeans} the remaining latents are distributed according to $p(c_{-j},u\mid c_j)$, and $\mpj$ and $\mmj$ are well defined as functions of $c_j$ (up to a set of probability zero). 
 
\begin{proof}
Fix a partially preserved factor $c_j$, so that $\pip>0$ and $\pim>0$. The quantity $\varepsilon(\phi)$ in \eqref{eq:slack} is the expectation of a nonnegative quantity, so restricting it to the events $\{a\in\Ap,\,a'\in\Am\}$ and $\{a\in\Am,\,a'\in\Ap\}$ gives a lower bound. Each of the two events has probability $\pip\pim$, which is the probability of independently sampling $a$ and $a'$ such that one of them preserves $c_j$ and the other changes it, so
\begin{align}
\varepsilon(\phi)\ \ge\ &\pip\pim\,\E\big[\|\phi(a,c,u)-\phi(a',c,u)\|^2\,\big|\,a\in\Ap,\,a'\in\Am\big]\nonumber\\
&+\pip\pim\,\E\big[\|\phi(a,c,u)-\phi(a',c,u)\|^2\,\big|\,a\in\Am,\,a'\in\Ap\big].
\end{align}
The two views enter \eqref{eq:slack} symmetrically, so the two conditional expectations on the right-hand side are equal. Therefore
\begin{equation}
\label{eq:app-mixed}
\varepsilon(\phi)\ \ge\ 2\pip\pim\,\E\big[\|\phi(a,c,u)-\phi(a',c,u)\|^2\,\big|\,a\in\Ap,\,a'\in\Am\big],
\end{equation}
where, conditionally on this event, $a\sim p_A(\cdot\mid\Ap)$ and $a'\sim p_A(\cdot\mid\Am)$ are sampled independently.
 
Next, rewrite the expectation over $(c,u)$ by first sampling $c_j$, and then sampling $(c_{-j},u)$ from $p(c_{-j},u\mid c_j)$. Since $(a,a')$ is independent of $(c,u)$, conditioning on $a\in\Ap$, $a'\in\Am$ does not change these distributions. The conditional expectation on the right-hand side of \eqref{eq:app-mixed} can then be written as
\begin{equation}
\E\big[\|\phi(a,c,u)-\phi(a',c,u)\|^2\,\big|\,a\in\Ap,\,a'\in\Am\big]=\E_{c_j}\Big[\E\big[\|\phi(a,c,u)-\phi(a',c,u)\|^2\,\big|\,c_j,\,a\in\Ap,\,a'\in\Am\big]\Big].
\end{equation}
For a fixed value of $c_j$, the first view does not depend on $a'$ and the second view does not depend on $a$, so
\begin{equation}
\begin{aligned}
\E\big[\phi(a,c,u)-\phi(a',c,u)\,\big|\,c_j,\,a\in\Ap,\,a'\in\Am\big]&=\E\big[\phi(a,c,u)\,\big|\,c_j,\,a\in\Ap\big]-\E\big[\phi(a',c,u)\,\big|\,c_j,\,a'\in\Am\big]\\
&=\mpj(c_j)-\mmj(c_j).
\end{aligned}
\end{equation}
Applying Jensen's inequality to the convex function $\|\cdot\|^2$, conditionally on $c_j$, gives
\begin{equation}
\E\big[\|\phi(a,c,u)-\phi(a',c,u)\|^2\,\big|\,c_j,\,a\in\Ap,\,a'\in\Am\big]\ \ge\ \big\|\mpj(c_j)-\mmj(c_j)\big\|^2.
\end{equation}
Combining this with \eqref{eq:app-mixed},
\begin{equation}
\label{eq:app-secondmoment}
\varepsilon(\phi)\ \ge\ 2\pip\pim\,\E_{c_j}\big\|\mpj(c_j)-\mmj(c_j)\big\|^2.
\end{equation}
Finally, since $\E\|X\|^2=\Var[X]+\|\E X\|^2$ for any square-integrable random vector $X$,
\begin{equation}
\label{eq:app-varsplit}
\E_{c_j}\big\|\mpj(c_j)-\mmj(c_j)\big\|^2=\Var\big[\mpj-\mmj\big]+\big\|\E_{c_j}\big[\mpj(c_j)-\mmj(c_j)\big]\big\|^2\ \ge\ \Var\big[\mpj-\mmj\big].
\end{equation}
Combining \eqref{eq:app-secondmoment} and \eqref{eq:app-varsplit} gives \eqref{eq:perfactor}.
 
To prove \eqref{eq:retention}, note that $\sqrt{\Var[X]}=\big(\E\|X-\E X\|^2\big)^{1/2}$ is the $L^2$ norm of the centred variable, and is therefore a seminorm on square-integrable functions of $c_j$. The conditional means are square-integrable, since by Jensen's inequality $\E_{c_j}\|\mpj(c_j)\|^2\le\E\big[\|\phi(a,c,u)\|^2\,\big|\,a\in\Ap\big]\le\E\|\phi\|^2/\pip<\infty$, and similarly for $\mmj$. Minkowski's inequality then gives
\begin{equation}
\sqrt{\Var[\mpj]}\ \le\ \sqrt{\Var\big[\mpj-\mmj\big]}+\sqrt{\Var[\mmj]},
\end{equation}
and applying \eqref{eq:perfactor} to the first term on the right-hand side gives \eqref{eq:retention}. In particular, if $\Var[\mmj]=0$ (for example, if $c_j$ is independent of $(c_{-j},u)$ and changed views carry no information about its original value), then $\mmj$ is a constant function of $c_j$ and $\Var[\mpj]\le\varepsilon(\phi)/(2\pip\pim)$. This completes the proof.
\end{proof}

\subsection{Sharpness of \cref{thm:perfactor}}
\label{app:proof-sharp}

The proof of \cref{thm:perfactor} uses three inequalities: it drops the pairs of views that both preserve or both change $c_j$, it applies Jensen's inequality given $c_j$, and it drops the squared mean in \eqref{eq:app-varsplit}. All three are equalities for a representation that encodes $c_j$ in views that preserve it, and is a fixed vector in views that change it, equal to the average representation of the preserving views. Fix a partially preserved factor $c_j$ and a measurable map $h:\mathcal{C}_j\to\R^k$ with $\E\|h(c_j)\|^2<\infty$ and $\E_{c_j}h(c_j)=0$, and consider
\begin{equation}
\label{eq:app-sharp}
\phi(a,c,u)=\begin{cases} h(c_j), & a\in\Ap,\\ 0, & a\in\Am.\end{cases}
\end{equation}
Here $\phi$ is written as a function of $a$; it is realised by an encoder $g$ for a data-generating process in which each view reveals whether its augmentation preserved $c_j$ and, where the construction needs it, the value of $c_j$ (for example when $\ut$ records them, as $u$ may change under every augmentation, and $f$ is injective). Sharpness is therefore over data-generating processes: the constants cannot be improved in general. The representation is deterministic given $(a,c_j)$, and in views that change $c_j$ it carries no information about $c_j$. Two views generated by augmentations that both preserve or both change $c_j$ have the same representation, and a pair of one preserving and one changing view has squared distance $\|h(c_j)\|^2$. Such pairs occur with probability $2\pip\pim$, therefore
\begin{equation}
\varepsilon(\phi)=2\pip\pim\,\E\|h(c_j)\|^2.
\end{equation}
The conditional means are $\mpj(c_j)=h(c_j)$ and $\mmj(c_j)=0$. Since $h$ has mean zero, $\Var[\mpj-\mmj]=\Var[\mpj]=\E\|h(c_j)\|^2=\varepsilon(\phi)/(2\pip\pim)$. Hence \eqref{eq:perfactor} holds with equality and $\Var[\mmj]=0$,  \eqref{eq:retention} also holds with equality.

\section{Proof of \cref{thm:exact}}
\label{app:proof-exact}

\begin{proof}
Suppose, for contradiction, that $\varepsilon(\phi)=0$. Since $\varepsilon(\phi)$ is the expectation of a nonnegative quantity, two views of the same observation then have the same representation almost surely, for almost every pair of augmentations. The preserving augmentations for which the local representation of \cref{def:local} holds and the ambiguous augmentations in $\Am$ both have positive probability, so we can fix such a pair $a^+\in\Ap$ and $a^-\in\Am$ with $\phi(a^+,c,u)=\phi(a^-,c,u)$ almost surely.
 
Consider the block assigned to $c_j$, $i:=\sigma_j$, and write $\psi_{j,a^+}:=\psi_j$; the argument below uses only $a^+$, so it applies unchanged when the block and the encoding depend on the preserving augmentation, as in \cref{app:proof-block}. Since $c_j$ is local, $\phi_i(a^+,c,u)=\psi_{j,a^+}(c_j)$. Exact alignment further gives $\phi_i(a^-,c,u)=\phi_i(a^+,c,u)$. Therefore,
\begin{equation}
\phi_i(a^-,c,u)=\psi_{j,a^+}(c_j)\qquad\text{almost surely}.
\end{equation}
The left-hand side is the block $Z_i$ of $g(\xt)$, where $\xt$ is the view generated by $a^-$. Since $\psi_{j,a^+}$ has a measurable inverse on its image, applying $\psi_{j,a^+}^{-1}$ to this block gives a measurable map $q$ with $q(\xt)=c_j$ almost surely.\footnote{Outside the image of $\psi_{j,a^+}$, which is a Borel set since $\psi_{j,a^+}$ is injective and measurable, $q$ can take any fixed value in $\mathcal{C}_j$.} This contradicts the assumption that $a^-$ is ambiguous for $c_j$. Hence, $\varepsilon(\phi)>0$.
\end{proof}

Note that the theorem permits statistical dependence between the factors. A changed view may contain partial or indirect information about $c_j$ through factors that depend on it, for example through a cause or an effect of $c_j$ in the causal graph. The contradiction requires only that this information does not determine the original value of $c_j$ exactly.

\subsection{Augmentation-Dependent Blocks, Additional Blocks and Entangled Representations}
\label{app:escape}

\Cref{thm:exact} leaves three possibilities: (i) $c_j$ is not local, (ii) $\varepsilon(\phi)>0$, or (iii) the views generated by changing augmentations determine the original value of $c_j$. If ambiguous augmentations have positive probability, (i) or (ii) must hold. Changing how the factor is organised in the representation does not avoid this.

\paragraph{Augmentation-dependent blocks and encodings.} The proof fixes a single preserving augmentation $a^+$ and uses only its block and its encoding, so the contradiction holds also if the block or the encoding varies with the preserving augmentation. When $\varepsilon(\phi)>0$, such variation only increases the lower bound of \cref{thm:block} (\cref{thm:block-general}).

\paragraph{Additional blocks.} Exact alignment requires the whole representations of the two views to coincide, and in particular their block $\sigma_j$; what the other blocks store plays no role in the proof. Additional blocks therefore do not remove the contradiction.

\paragraph{Entangled representations.} A representation that stores only entangled functions of several factors is not local for an individual factor, and \cref{thm:exact} does not apply. It is still constrained by \cref{thm:perfactor}, which holds for a representation of any form.

\section{Proof of \cref{thm:block}}
\label{app:proof-block}

We prove a more general statement, in which the block and the encoding of $c_j$ may depend on the preserving augmentation. Suppose that for almost every $a\in\Ap$ there are a block $\sigma_j(a)\in\{1,\dots,K\}$ and an injective measurable map $\psi_{j,a}$, with measurable inverse on its image, such that $\phi_{\sigma_j(a)}(a,c,u)=\psi_{j,a}(c_j)$ almost surely; a local factor (\cref{def:local}) is the case $\sigma_j(a)=\sigma_j$ and $\psi_{j,a}=\psi_j$. For $a,a'$ drawn independently from $p_A(\cdot\mid\Ap)$, the \emph{block-switching index} $\kappa_j:=\Pr[\sigma_j(a)\neq\sigma_j(a')]$ measures how often the block changes, and the \emph{encoding gap} $\chi_j:=\E\big[\|\psi_{j,a}(c_j)-\psi_{j,a'}(c_j)\|^2\,\big|\,\sigma_j(a)=\sigma_j(a')\big]$ measures how much the encoding changes within a block ($\chi_j:=0$ if $\kappa_j=1$). The non-designated pairs are $N_j:=\big(\Am\times\{0,\dots,K\}\big)\cup\big\{(a,r):a\in\Ap,\ r\neq\sigma_j(a)\big\}$, and $\Delta_j$ is defined by \eqref{eq:leakage} with this $N_j$.

\begin{theorem}[General form of \cref{thm:block}]
  \label{thm:block-general}
  Let $c_j$ be partially preserved and represented as above, with $\Var[\psi_{j,a}(c_j)]\ge v>0$ for almost every $a\in\Ap$. Then
  \begin{equation}
    \label{eq:block-general}
    \varepsilon(\phi)\ \ge\ 2\pip\big(\pim+\pip\kappa_j\big)\big(\sqrt{v}-\sqrt{\Delta_j}\big)_+^2+(\pip)^2(1-\kappa_j)\,\chi_j .
  \end{equation}
\end{theorem}

For a local factor, $\kappa_j=\chi_j=0$ and \eqref{eq:block-general} is \eqref{eq:block}.

\begin{proof}
We first prove a lower bound for a single pair of augmentations and then sum these pairwise contributions.
 
Fix $a\in\Ap$ for which the representation above holds with $\Var[\psi_{j,a}(c_j)]\ge v$, and let $i=\sigma_j(a)$. Consider any $a'\in A$ such that $(a',i)\in N_j$ and $\Var\big[\E[\phi_i(a',c,u)\mid c_j]\big]\le\Delta_j$; by the definition \eqref{eq:leakage} of $\Delta_j$ as an essential supremum, the second condition holds for almost every such $a'$. For this fixed pair, the expectations below are over $(c,u)$ and the two augmentation draws. By assumption, the block $Z_i$ of the first view is $\psi_{j,a}(c_j)$, therefore
\begin{equation}
\E\big\|\phi_i(a,c,u)-\phi_i(a',c,u)\big\|^2=\E\big\|\psi_{j,a}(c_j)-\phi_i(a',c,u)\big\|^2=\E_{c_j}\Big[\E\big[\|\psi_{j,a}(c_j)-\phi_i(a',c,u)\|^2\,\big|\,c_j\big]\Big],
\end{equation}
where the inner expectation is over $(c_{-j},u)\sim p(c_{-j},u\mid c_j)$ and the augmentation draw. Given $c_j$, the vector $\psi_{j,a}(c_j)$ is fixed, so applying conditional Jensen's inequality gives
\begin{equation}
\E\big\|\phi_i(a,c,u)-\phi_i(a',c,u)\big\|^2\ \ge\ \E_{c_j}\big\|\psi_{j,a}(c_j)-\E[\phi_i(a',c,u)\mid c_j]\big\|^2.
\end{equation}
Since the second moment of a random variable is at least its variance,
\begin{equation}
\E_{c_j}\big\|\psi_{j,a}(c_j)-\E[\phi_i(a',c,u)\mid c_j]\big\|^2\ \ge\ \Var\big[\psi_{j,a}(c_j)-\E[\phi_i(a',c,u)\mid c_j]\big].
\end{equation}
Since $X\mapsto\sqrt{\Var[X]}$ is a seminorm on square-integrable random variables, the reverse triangle inequality gives
\begin{equation}
\Var\big[\psi_{j,a}(c_j)-\E[\phi_i(a',c,u)\mid c_j]\big]\ \ge\ \Big(\sqrt{\Var[\psi_{j,a}(c_j)]}-\sqrt{\Var\big[\E[\phi_i(a',c,u)\mid c_j]\big]}\Big)_+^2.
\end{equation}
By assumption, $\Var[\psi_{j,a}(c_j)]\ge v$, and $\Var\big[\E[\phi_i(a',c,u)\mid c_j]\big]\le\Delta_j$. Consequently, combining the inequalities above, we obtain
\begin{equation}
\label{eq:app-pair}
\E\big\|\phi_i(a,c,u)-\phi_i(a',c,u)\big\|^2\ \ge\ \big(\sqrt{v}-\sqrt{\Delta_j}\big)_+^2\qquad\text{whenever } a\in\Ap,\ i=\sigma_j(a) \text{ and } (a',i)\in N_j.
\end{equation}
 
We now sum these contributions. As in \cref{app:proof-perfactor}, we restrict $\varepsilon(\phi)$ to events of positive probability, now split into three disjoint events: (i) one augmentation preserves $c_j$ and the other changes it, which has probability $2\pip\pim$; (ii) both preserve $c_j$ and use different blocks, which by the definition of $\kappa_j$ has probability $(\pip)^2\kappa_j$; (iii) both preserve $c_j$ and use the same block, which has probability $(\pip)^2(1-\kappa_j)$. The remaining pairs, in which both augmentations change $c_j$, contribute a nonnegative amount, and, as in \cref{app:proof-perfactor}, the two orders of a preserving and a changing augmentation give the same contribution. Therefore
\begin{align}
\varepsilon(\phi)\ \ge\ &2\pip\pim\,\E\big[\|\phi(a,c,u)-\phi(a',c,u)\|^2\,\big|\,a\in\Ap,\,a'\in\Am\big]\nonumber\\
&+(\pip)^2\kappa_j\,\E\big[\|\phi(a,c,u)-\phi(a',c,u)\|^2\,\big|\,a,a'\in\Ap,\,\sigma_j(a)\neq\sigma_j(a')\big]\nonumber\\
&+(\pip)^2(1-\kappa_j)\,\E\big[\|\phi(a,c,u)-\phi(a',c,u)\|^2\,\big|\,a,a'\in\Ap,\,\sigma_j(a)=\sigma_j(a')\big].
\label{eq:app-three}
\end{align}
Next we bound the three conditional expectations.
 
First, consider pairs with $a\in\Ap$ and $a'\in\Am$. Every block under $a'$ is non-designated for $c_j$, so $(a',\sigma_j(a))\in N_j$. Restricting the squared distance to the block $Z_{\sigma_j(a)}$ and applying \eqref{eq:app-pair} gives
\begin{equation}
\E\big[\|\phi(a,c,u)-\phi(a',c,u)\|^2\,\big|\,a\in\Ap,\,a'\in\Am\big]\ \ge\ \big(\sqrt{v}-\sqrt{\Delta_j}\big)_+^2.
\end{equation}
 
Second, consider pairs with $a,a'\in\Ap$ such that $\sigma_j(a)\neq\sigma_j(a')$. In this case, the block $i=\sigma_j(a)$ is not the designated block for $c_j$ under $a'$, and hence $(a',i)\in N_j$. In the same way, the block $i'=\sigma_j(a')$ is not designated under $a$, and hence $(a,i')\in N_j$. Since the blocks $Z_i$ and $Z_{i'}$ are disjoint, the squared distance is at least the sum of the squared distances in these two blocks. Applying \eqref{eq:app-pair} to each of them, the second time with the roles of $a$ and $a'$ exchanged, gives
\begin{equation}
\E\big[\|\phi(a,c,u)-\phi(a',c,u)\|^2\,\big|\,a,a'\in\Ap,\,\sigma_j(a)\neq\sigma_j(a')\big]\ \ge\ 2\big(\sqrt{v}-\sqrt{\Delta_j}\big)_+^2.
\end{equation}
 
Third, consider pairs with $a,a'\in\Ap$ such that $\sigma_j(a)=\sigma_j(a')=:i$. Both views store $c_j$ in the block $Z_i$, so restricting the squared distance to this block gives $\|\psi_{j,a}(c_j)-\psi_{j,a'}(c_j)\|^2$. By the definition of $\chi_j$, its average over $c_j$ and over $a,a'$ given this event is $\chi_j$, so
\begin{equation}
\E\big[\|\phi(a,c,u)-\phi(a',c,u)\|^2\,\big|\,a,a'\in\Ap,\,\sigma_j(a)=\sigma_j(a')\big]\ \ge\ \chi_j.
\end{equation}
 
Substituting the three bounds into \eqref{eq:app-three} gives
\begin{equation}
\varepsilon(\phi)\ \ge\ 2\pip\pim\big(\sqrt{v}-\sqrt{\Delta_j}\big)_+^2+2(\pip)^2\kappa_j\big(\sqrt{v}-\sqrt{\Delta_j}\big)_+^2+(\pip)^2(1-\kappa_j)\chi_j,
\end{equation}
which is \eqref{eq:block-general}, since $2\pip\pim+2(\pip)^2\kappa_j=2\pip\big(\pim+\pip\kappa_j\big)$. This proves the claim.
\end{proof}
 
The two terms beyond \eqref{eq:block} are nonnegative, so for given $v$ and $\Delta_j$ a block or an encoding that varies with the preserving augmentation can only increase the lower bound: these terms count pairs of preserving views that disagree on where or how $c_j$ is stored.
 
\paragraph{Leakage and causal structure.} In preserving views, leakage into non-designated blocks comes only through the dependence between factors. Suppose that, for some $a\in\Ap$ and $r\neq\sigma_j(a)$, the block $\phi_r(a,c,u)$ is independent of $c_j$ given $(c_{-j},u)$, that is, it carries no information about $c_j$ beyond the other factors and the exogenous variables. Then $\E[\phi_r(a,c,u)\mid c,u]=h_r(c_{-j},u)$ for some function $h_r$, and
\begin{equation}
\E[\phi_r(a,c,u)\mid c_j]=\E\big[h_r(c_{-j},u)\,\big|\,c_j\big].
\end{equation}
If $c_j$ is independent of the other factors, then, since $c$ is independent of $u$, $c_j$ is independent of $(c_{-j},u)$. The right-hand side then does not depend on $c_j$, and the pair $(a,r)$ contributes nothing to $\Delta_j$. If instead $c_j$ has a cause or an effect among the other factors, the distribution of $c_{-j}$ given $c_j$ varies with $c_j$, and a block that encodes such a factor can contribute to $\Delta_j$, even though it carries no information about $c_j$ beyond that factor. This is how the causal structure of the data enters \cref{thm:block-general} through its block-switching term; for a local factor it enters only through the designated block of changed views.
 
\subsection{Sharpness of \cref{thm:block,thm:block-general}}
\label{app:block-sharp}
 
We now show that \eqref{eq:block}, and each of the terms in \eqref{eq:block-general}, can be attained with equality. Fix a partially preserved factor $c_j$ and an injective measurable map $\psi:\mathcal{C}_j\to\R^d$ with measurable inverse on its image and $\Var[\psi(c_j)]=v$. In the second and third examples, we split $\Ap$ into two disjoint sets $A_1$ and $A_2$ with $p_A(A_1)=p\,\pip$ and $p_A(A_2)=(1-p)\,\pip$ for some $p\in(0,1)$. In all examples the residual block $Z_0$ is empty. As in \cref{app:proof-sharp}, each representation below is written as a function of $a$ and is realised by an encoder for a suitable data-generating process.
 
\paragraph{Leakage.} Let $K=1$, so that $Z_1$ contains all coordinates, and fix $t\in[0,1]$. Consider
\begin{equation}
\phi(a,c,u)=\begin{cases} \psi(c_j), & a\in\Ap,\\ \E\,\psi(c_j)+t\big(\psi(c_j)-\E\,\psi(c_j)\big), & a\in\Am.\end{cases}
\end{equation}
The factor $c_j$ is local with $\sigma_j=1$ and $\psi_j=\psi$, hence $\kappa_j=\chi_j=0$. The only non-designated blocks with nonzero dimension are the blocks $Z_1$ of changing views, for which $\Var\big[\E[\phi_1(a,c,u)\mid c_j]\big]=t^2v$, so $\Delta_j=t^2v$. Only pairs of one preserving and one changing view have nonzero squared distance, $(1-t)^2\|\psi(c_j)-\E\,\psi(c_j)\|^2$, so
\begin{equation}
\varepsilon(\phi)=2\pip\pim(1-t)^2v=2\pip\pim\big(\sqrt{v}-\sqrt{\Delta_j}\big)^2,
\end{equation}
and \eqref{eq:block} holds with equality.
 
\paragraph{Block switching.} Let $K=2$ with $|Z_1|=|Z_2|=d$, and consider
\begin{equation}
\phi(a,c,u)=\begin{cases} \big(\psi(c_j),\E\,\psi(c_j)\big), & a\in A_1,\\ \big(\E\,\psi(c_j),\psi(c_j)\big), & a\in A_2,\\ (\E\,\psi(c_j),\E\,\psi(c_j)), & a\in\Am.\end{cases}
\end{equation}
Here $\sigma_j(a)=1$ for $a\in A_1$ and $\sigma_j(a)=2$ for $a\in A_2$, so $\kappa_j=2p(1-p)$, and within each block the encoding is $\psi$, so $\chi_j=0$. Every non-designated block is equal to the constant $\E\,\psi(c_j)$, so $\Delta_j=0$. A pair of one preserving and one changing view has expected squared distance $v$, a pair with one augmentation in $A_1$ and the other in $A_2$ has expected squared distance $2v$, and all other pairs have distance zero. Therefore
\begin{equation}
\varepsilon(\phi)=2\pip\pim v+2(\pip)^2\kappa_j v=2\pip\big(\pim+\pip\kappa_j\big)v,
\end{equation}
and \eqref{eq:block-general} holds with equality.
 
\paragraph{Augmentation-dependent encoding.} Let $K=1$, and consider
\begin{equation}
\phi(a,c,u)=\begin{cases} \psi(c_j), & a\in A_1,\\ 2\E\,\psi(c_j)-\psi(c_j), & a\in A_2,\\ \E\,\psi(c_j), & a\in\Am.\end{cases}
\end{equation}
The map $2\E\,\psi(c_j)-\psi$ is injective with measurable inverse on its image, has mean $\E\,\psi(c_j)$ and variance $v$, so the representation above holds with $\sigma_j(a)=1$ and $\kappa_j=0$. The changing views are constant, so $\Delta_j=0$. Two preserving augmentations use different encodings with probability $2p(1-p)$, and then the squared distance is $\|2(\psi(c_j)-\E\,\psi(c_j))\|^2$, with expectation $4v$. Hence $\chi_j=8p(1-p)v$, and
\begin{equation}
\varepsilon(\phi)=2\pip\pim v+(\pip)^2\cdot2p(1-p)\cdot4v=2\pip\pim v+(\pip)^2\chi_j,
\end{equation}
so \eqref{eq:block-general} again holds with equality.
 
\section{Experiments}
\label{app:tests}

All numbers in this appendix and in \cref{sec:motivation,sec:tests} are computed from stored per-run measurements by the scripts that render the figures.

\subsection{Setup}
\label{app:setup}

\paragraph{Data and training.} We use Causal3DIdent \citep{vonkugelgen2021self}: the coupled classes (Hare, Dragon), in which the object hue is a deterministic function of the background and spotlight hues, and the five anchored classes, in which it is set by the class. The encoder is a ResNet18 \citep{he2016} with an MLP head whose 8-dimensional output is normalised to unit length; this is the representation $\phi$ seen by the loss, and every quantity is measured on it. We train with the SimCLR loss \citep{chen2020simple} (temperature 0.1, batch size 256, Adam with learning rate $10^{-4}$, 50k steps, $224\times224$ images), with augmentations drawn independently for the two views. \Cref{tab:policies} lists the policies, implemented with torchvision 0.17.2; the same implementation produces the training views and the preservation labels.

\begin{table*}[t]
\centering
\small
\caption{Augmentation policies. The colour block is SimCLR's \texttt{ColorJitter}(brightness 0.8, contrast 0.8, saturation 0.8, hue 0.2) followed by \texttt{RandomGrayscale}; hue $0.2$ is a rotation drawn uniformly from $\pm0.2$ of the colour circle.}
\label{tab:policies}
\resizebox{\textwidth}{!}{%
\begin{tabular}{@{}lllll@{}}
\toprule
Policy & Geometry (every draw) & Colour & Classes & Encoders\\
\midrule
SimCLR variant, $q$ & crop area 0.8--1, flip $p=0.5$ & with prob.\ $q$: jitter ($p=1$), then grayscale ($p=0.2$) & coupled: $q=0.05,0.1,0.2,0.5$ & 12\\
 & & & anchored: $q=0.05,0.1,0.2,0.5,0.8$ & 6\\
SimCLR, unmodified & crop area 0.08--1, flip $p=0.5$ & jitter ($p=0.8$), then grayscale ($p=0.2$) & coupled & 3\\
Hue rotation & none & hue rotation only, every draw & coupled, anchored & 2\\
RandAugment & \multicolumn{2}{l}{two of 14 geometric and photometric operations per draw, magnitude $M=28$ of 30} & coupled & 1\\
Forced retention & \multicolumn{2}{l}{SimCLR variant, $q=0.2$; spotlight-hue read-out from all 8 coordinates, weight $\lambda\in\{0.1,0.3,1,3\}$} & coupled & 12\\
Localised forcing & \multicolumn{2}{l}{SimCLR variant, $q=0.2$; read-out from coordinates 0--1 only, penalty $w\in\{0,1,10,100\}$ on coordinates 2--7} & coupled & 8\\
\bottomrule
\end{tabular}}
\end{table*}

\paragraph{Forcing.} Both forcing designs add to the SimCLR loss a linear read-out of the source image's spotlight hue, as $(\sin,\cos)$, from both views. Forced retention reads it from all 8 coordinates; localised forcing reads it from coordinates 0--1 and adds a penalty of weight $w$ on any spotlight-hue signal in coordinates 2--7. The coupled variant, the unmodified policy and forced retention use three seeds, localised forcing two, and the remaining designs one.

\paragraph{Estimation.} We estimate $\varepsilon$ on 20{,}000 held-out images with two independently augmented views each. For $m_j^\pm$ we bin $c_j$ into 20 bins (circular bins for hues) and average the representation within each bin, separately over preserving and changing draws. The plug-in variance of these averages is biased upward by sampling noise, which would create violations where the theorem predicts small values; we therefore split the images into two halves, form $\mpj-\mmj$ in each, and take the covariance of the halves across bins. The halves' noise is independent, so the estimate is unbiased, and it can be slightly negative when the true value is near zero. Intervals are 95\% bootstrap intervals over 1000 resamples. Core and always-changed factors make the budget infinite or $\Var[\mpj-\mmj]$ undefined, so they are not tested. Retention is the held-out $R^2$ of a linear probe from the representation of an augmented view.

\subsection{How preservation is labelled}
\label{app:preservation}

For each draw $a$ and factor $c_j$ we compute the shift $\Delta c_j(a)$ that $a$ induces, in units of the normalised factor, and label the draw preserving if $|\Delta c_j|<\delta\sigma_j$. The shift is a deterministic function of the operations and parameters recorded for the draw:
(i) \emph{exact zeros} for operations that cannot move the factor (photometric operations on positions, rotations and depth; flips on hues and depth; crops on hues and rotations);
(ii) \emph{closed forms} where the effect follows from the image geometry: a crop with centre $c$ and relative width $s$ maps an apparent position $p$ to $(p-c)/s$ (we use the expected absolute shift over the factor's distribution, so that the label depends on the draw only); a flip maps the horizontal and spotlight positions $p\mapsto-p$ and leaves no rotation of the original chiral object readable; colour jitter rotates each hue by its recorded shift; grayscale removes the hue; and RandAugment's translations, rotations and shears have analogous closed forms;
(iii) \emph{fitted curves} for the pairs without a closed form (depth and spotlight position under a crop, and RandAugment's photometric operations on the hues), fitted with an oracle ResNet18 trained to predict the factors from clean images (held-out $R^2>0.95$ for every factor).

\paragraph{Validation.} We validated the closed forms against ground truth on a procedural renderer: we render a scene, augment it, and recover the shifted factor by searching for the factor value whose render best matches the augmented image. Predicted and true shifts correlate at 0.991 for colour jitter on the object hue, 0.938 on the background hue, 0.996 for translation and 0.859 for crops on the horizontal position. Agreement with the oracle's read-out of augmented images was not used for validation, because the oracle is unreliable on augmented images, which lie off its training distribution.

\paragraph{Labelling errors cannot create violations.} \Cref{thm:perfactor} holds for \emph{any} partition of the augmentations into two sets, with $m_j^\pm$ and $\pi_j^\pm$ computed from that partition, and we compute $\pi_j^\pm$ from the same labels that partition the draws. A mislabelled draw can therefore make a test less sharp, but cannot produce a violation.

\subsection{Robustness to the preservation threshold}
\label{app:delta}

Labels are computed from stored raw shifts, so other thresholds require no retraining. \Cref{tab:delta} shows that for $\delta\in\{0.1,0.2,0.3\}$ the partially preserved factors barely change, there are no violations, and the largest budget use is between 22\% and 25\%; every one of the 39 non-vacuous spotlight-hue tests at $\delta=0.2$ remains non-vacuous at $\delta=0.1$ and $0.3$. At $\delta=0$ (exact preservation), small shifts that occur on every draw, such as the reframing of every crop, make some factors always changed.

\begin{table}[h]
\centering
\small
\setlength{\tabcolsep}{3pt}
\caption{Threshold robustness. Top: number of partially preserved factors (of ten) per policy. Bottom: \cref{thm:perfactor} over all 44 encoders.}
\label{tab:delta}
\begin{tabular}{@{}lcccc@{}}
\toprule
$\delta$ & $0$ & $0.1$ & $0.2$ & $0.3$\\
\midrule
SimCLR, unmodified & 6 & 9 & 9 & 9\\
SimCLR variant & 8--9 & 9 & 9 & 8\\
Hue rotation & 0 & 3 & 3 & 3\\
RandAugment & 4 & 7 & 7 & 7\\
\midrule
Tested cells & 329 & 374 & 374 & 344\\
Violations & 0 & 0 & 0 & 0\\
Non-vacuous & 89 & 99 & 96 & 96\\
$\max r_j$ & 0.265 & 0.246 & 0.230 & 0.216\\
\bottomrule
\end{tabular}
\end{table}

\subsection{RandAugment}
\label{app:randaugment}

\begin{figure}[h]
\centering
\includegraphics[width=\columnwidth]{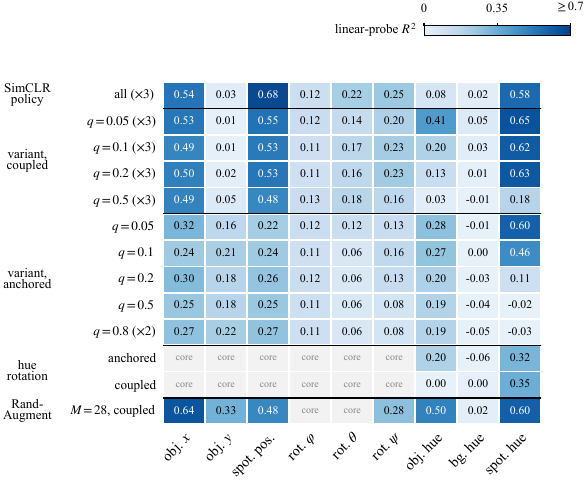}
\caption{As \cref{fig:retention-heatmap}, including RandAugment at $M=28$.}
\label{fig:retention-all}
\end{figure}

\Cref{fig:retention-all} shows which factors the RandAugment encoder ($M=28$) of \cref{sec:t41,fig:t41-ra} retains. The floor of \cref{thm:block} for this encoder is at most 0.04\% of $\varepsilon$.

\subsection{Measuring the floor of \cref{thm:block}}
\label{app:t45}

\begin{figure}[h]
\centering
\includegraphics[width=\columnwidth]{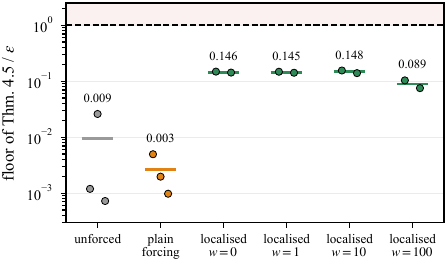}
\caption{Floor of \cref{thm:block} as a fraction of $\varepsilon$, spotlight hue; the theorem bounds it by 1 (dashed). Dots: seeds; bars and numbers: means. Plain forcing: $\lambda=1$; localised: penalty weight $w$.}
\label{fig:t45-floors}
\end{figure}

We partition the 8 output coordinates into the blocks $(0,1)$, $(2,3)$, $(4,5)$ and $(6,7)$. For each coordinate we estimate, with the split-half estimator, how much its conditional mean varies with $c_j$, separately on preserving and changing views; a block's signal is the sum over its coordinates. The read-out strength $v$ is the signal of the designated block on preserving views, and $\Delta_j$ is the largest signal in any other block on preserving views or in any block on changing views. With the designated block fixed, the floor of \cref{thm:block} is $2\pip\pim(\sqrt v-\sqrt{\Delta_j})_+^2$. Measuring $\Delta_j$ with all augmentations pooled gives a value no larger than \eqref{eq:leakage}, so it can only raise the floor. Localised encoders use the block $(0,1)$ fixed before training; all other encoders use the block that maximises the floor. \Cref{fig:t45-floors} shows the floor for every encoder of the three block-structure designs. The largest floor is 2.6\% of $\varepsilon$ over all encoders trained with SimCLR alone, 1.4\% for plain forcing and 15.6\% for localised forcing.

\subsection{Predictions for localised forcing}
\label{app:prereg}

Before training the localised encoders we recorded five predictions (\cref{tab:prereg}). T1 is \cref{thm:block}; T2--T4 check that localised forcing produces a local factor; T5 was a guess at the direction of an effect, not a consequence of the theory. T5 failed because the heaviest penalty damages retention ($R^2$ falls from 0.94 to 0.71), and an encoder that retains less pays less.

\begin{table*}[t]
\centering
\small
\caption{Predictions recorded before training the localised encoders (two seeds each), and outcomes.}
\label{tab:prereg}
\begin{tabular}{@{}llll@{}}
\toprule
& Prediction & Outcome & \\
\midrule
T1 & floor $\le\varepsilon$ in every run & largest floor $=0.156\,\varepsilon$ & held\\
T2 & at $w\ge10$, largest other-block signal on preserving views $<25\%$ of $v$ & $\le0.0001$ vs.\ $v\ge0.22$ & held\\
T3 & at $w\ge10$, floor $\ge0.01\,\varepsilon$ & $0.075$--$0.156\,\varepsilon$ & held\\
T4 & where T2 holds, $\Delta_j$ comes from changing views & designated block on changing views, every run & held\\
T5 & $\varepsilon$ at $w=100$ $\ge$ $\varepsilon$ at $w=0$, per seed & $0.057$ vs.\ $0.064$; $0.056$ vs.\ $0.067$ & failed\\
\bottomrule
\end{tabular}
\end{table*}

\subsection{Data notes}
\label{app:tests-notes}

In the eight localised encoders, the spotlight position was labelled as changed on every draw, whereas every other encoder with the same policy has $\pip=0.50$ for it; the most likely cause is an outdated version of the label map for this factor. It is therefore untested in these encoders (64 instead of 72 cells); all other factors have the same preservation probabilities as in the other runs, and no spotlight-hue result is affected. One factor in one encoder (object $x$-position, SimCLR variant, $q=0.05$) has no probe result, so 201 of the 202 cells of encoders trained with SimCLR alone are probed.

\end{document}